\documentclass[letterpaper]{article} 
\usepackage[preprint]{aaai2027}  
\usepackage[hyphens]{url}  
\usepackage{graphicx} 
\usepackage{natbib}  
\usepackage{caption} 
\usepackage{algorithm}
\usepackage{algorithmic}

\usepackage{newfloat}
\usepackage{listings}
\DeclareCaptionStyle{ruled}{labelfont=normalfont,labelsep=colon,strut=off} 
\floatstyle{ruled}
\newfloat{listing}{tb}{lst}{}
\floatname{listing}{Listing}

\usepackage{booktabs}

\usepackage{amsmath}
\usepackage{amssymb}

\usepackage{xcolor}     
\usepackage{colortbl}   
\nocopyright

\title{Beyond Text Anchors: Learning Discriminative Visual Details for Domain-Generalized Class-Incremental Learning}
\author{
    Ruihua Ding\textsuperscript{\rm a,\ensuremath{\dagger}},
    Yulin He\textsuperscript{\rm a,\ensuremath{\dagger}},
    Wei Chen\textsuperscript{\rm a,*},
    Xiaoguang Mao\textsuperscript{\rm a}
}
\affiliations{
    \textsuperscript{\rm a}College of Computer Science and Technology,\\
    National University of Defense Technology, Changsha, China\\
    \{dingruihua, heyulin, chenwei, xgmao\}@nudt.edu.cn
}

\begin{document}

\maketitle

\begingroup
\renewcommand{\thefootnote}{\fnsymbol{footnote}}
\footnotetext[2]{These authors contributed equally to this work.}
\footnotetext[1]{Wei Chen is the corresponding author.}
\endgroup

\begin{abstract}
Class-incremental learning (CIL) aims to learn new classes while retaining previously acquired knowledge. Vision-language models (VLMs) provide rich multimodal priors for generalizable CIL, but continual adaptation may make catastrophic forgetting more consequential. Existing evaluations mainly measure class- and task-level forgetting on predefined splits, leaving domain-generalization forgetting largely unexplored. To fill this gap, we collect diverse samples for each class across a wide range of domains, establishing a new benchmark for comprehensively and reliably assessing how cross-domain robustness evolves throughout CIL. Evaluating existing CIL methods on this benchmark reveals severe domain-generalization forgetting: models increasingly overfit to the training domains and progressively lose the robustness inherited from pretrained VLMs.
To address this issue, we propose Text-Anchor Prior-Suppressed Dual Adaptation (TPSDA), which combines visual LoRA for controlled representation adaptation with class memory for exemplar-free knowledge retention. A text-anchor prior suppression objective reduces reliance on textual class anchors, encouraging VLMs to capture discriminative visual details otherwise obscured by the dominant text prior. Experiments show that TPSDA substantially improves CIL performance on the source domains while more effectively preserving the domain-generalization capability inherited from pretrained VLMs. Code is available in supplementary materials.
\end{abstract}


\section{Introduction}
Class-incremental learning (CIL) requires a model to learn disjoint sets of new classes from a sequence of tasks while retaining the ability to recognize all previously learned classes~\cite{rebuffi2017icarl}. Large-scale pretrained vision-language models (VLMs), such as CLIP~\cite{clip}, provide a new foundation for CIL. Trained on large collections of image--text pairs, 
VLMs encode broad multimodal knowledge that provides semantic priors for recognizing new classes and strong generalization across domains.
As this knowledge base expands, catastrophic forgetting~\cite{french1999catastrophic} in VLM-based CIL erodes not only old-class knowledge but also the cross-domain generalization inherited from pretraining, making their joint preservation imperative.

\begin{figure}[!t]
\centering
\includegraphics[width=\columnwidth]{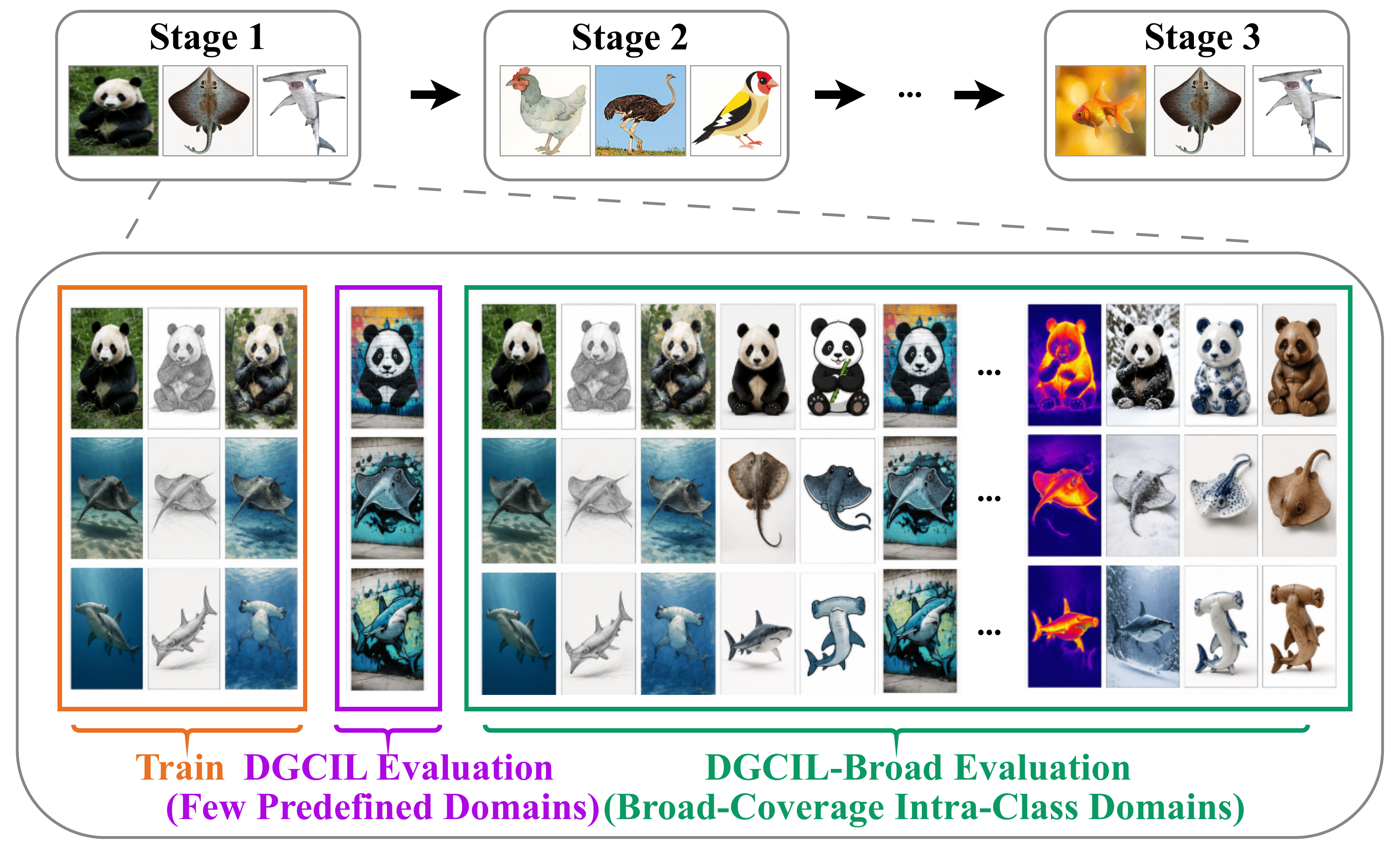}
\caption{Comparison of DGCIL evaluation protocols. Conventional DGCIL evaluates domain generalization over a small set of predefined domains shared across categories. DGCIL-Broad evaluates broad-coverage domain generalization using densely sampled intra-class visual variations.}
\label{fig:dgcil_broad_comparison}
\end{figure}

Existing CIL methods typically measure this forgetting as the performance decline on historical classes or tasks after learning new ones~\cite{french1999catastrophic,coda,engine,RAPF}. 
However, they typically evaluate performance on limited public-data splits, leaving the assessment of open-world domain generalization largely unexplored.
Domain generalization methods seek domain-invariant representations~\cite{shu2023clipood,gupta2025osloprompt,zhou2022domain}, and several recent studies have extended this objective to Domain-Generalized Class-Incremental Learning (DGCIL)~\cite{simon2022generalizing,peng2024multivariate,xie2026cross}. However, these methods have not been extended to VLMs.
As illustrated in Fig.~\ref{fig:dgcil_broad_comparison}, existing DGCIL evaluations typically cover only a small set of predefined domains. 
This sparse sampling cannot capture the complex and continuous intra-class visual variations encountered in the open world, potentially yielding a biased estimate of domain generalization.

To this end, we introduce DGCIL-Broad to address this evaluation gap, which extends CIL evaluation beyond closed class and task splits toward broad-coverage cross-domain settings. 
However, constructing a benchmark that exhaustively covers open-world scenarios is far from trivial. Large-scale web image retrieval~\cite{gadre2023datacomp} and the powerful capability of modern multimodal models\cite{achiam2023gpt} now make it practical to rapidly and accurately assemble such diverse per-category samples. Leveraging these data sources, we construct ImageNet-R-BC, which organizes per-class samples along seven domain axes that jointly cover rendering and contextual variations, thereby broadening intra-class domain coverage.

Based on this benchmark, we systematically evaluate existing VLM-based CIL methods~\cite{continualclip}. As shown in Table.~\ref{tab:imagenet-r-bc-summary} and Table.~\ref{tab:imagenet-r-cil}, existing VLM-based methods~\cite{engine,RAPF} achieve strong accuracy on the training domains yet progressively lose the cross-domain robustness inherited from the pretrained VLM, revealing severe domain-generalization forgetting.

To address this problem, we propose Text-Anchor Prior-Suppressed Dual Adaptation (TPSDA), an exemplar-free VLM-based method that requires no source-domain information and jointly adapts the visual and text spaces. Visual LoRA applies low-rank updates to the frozen image encoder for controlled visual adaptation, while class memory augments the frozen text prototypes with learnable class-specific residuals to retain knowledge across incremental stages and alleviate catastrophic forgetting. As the strong pretrained text-anchor prior can reduce the pressure on both modules to learn discriminative visual evidence, we further introduce Text-Anchor Prior Suppression (TPS), which attenuates the ground-truth text direction within image features during training, compelling both modules to learn the visual detail the prior otherwise obscures and yielding representations both discriminative and domain-invariant.



The contributions of this work are summarized as follows.
\begin{itemize}
    \item We introduce DGCIL-Broad and construct ImageNet-R-BC to evaluate how the cross-domain generalization inherited from pretrained VLMs is preserved throughout class-incremental learning. To the best of our knowledge, ImageNet-R-BC is the first benchmark designed to measure domain-generalization forgetting over broad intra-class visual variations along a class-incremental stream.
    
    \item We propose TPSDA, which combines visual LoRA and class memory for dual adaptation and uses Text-Anchor Prior Suppression to attenuate the dominant text-anchor prior, steering both modules toward discriminative visual evidence so as to preserve the cross-domain generalization inherited from the pretrained VLM.

    \item We demonstrate that TPSDA preserves the cross-domain generalization of VLM throughout class-incremental learning versus strong DG and state-of-the-art CIL baselines. Notably, TPSDA outperforms the strongest replay-free baseline by at least 2.19\% in average accuracy on Known classes in ImageNet-R-BC across all settings.

\end{itemize}

\section{Related Work}

\subsection{Class-Incremental Learning}

Class-incremental learning addresses the stability--plasticity dilemma through replay of stored or synthesized samples~\cite{rebuffi2017icarl,aljundi2019gradient,shin2017continual}, distillation from previous models~\cite{lwf,hou2018lifelong,kang2022class}, and regularization of parameters important to earlier tasks~\cite{EWC,lee2017overcoming}. For pretrained vision-language models, recent work increasingly relies on parameter-efficient adaptation to preserve the pretrained backbone. CODA-Prompt~\cite{coda} learns task-adaptive prompts, while RAPF~\cite{RAPF} and ENGINE~\cite{engine} introduce LoRA or adapter modules for incoming tasks. These methods are primarily evaluated on the observed task distributions. It therefore remains unclear whether parameter-efficient continual adaptation preserves the cross-domain generalization inherited from pretraining.

\subsection{Domain Generalization}

Domain generalization (DG) learns from one or more source domains and aims to generalize to unseen target domains without accessing target-domain data during training~\cite{zhou2022domain}. Conventional approaches learn invariant representations~\cite{arjovsky2019invariant,lv2022causality}, or enlarge the source distribution through data and feature augmentation~\cite{zhang2017mixup,mixstyle}. MixStyle mixes instance-level feature statistics to synthesize new styles. Vision-language models have extended DG through prompt adaptation and text-aware objectives. Prompt-learning methods~\cite{CoOp,seeclip,gupta2025osloprompt} adapt the textual classifier to downstream distributions, whereas CLIPood~\cite{shu2023clipood} uses semantic relations in the text space to construct a margin-aware fine-tuning objective. These methods improve cross-domain robustness within a fixed training episode, but do not address its retention across a class-incremental stream.

\subsection{Domain Generalization in Class-Incremental Learning}

Domain-generalized class-incremental learning combines cross-domain recognition with resistance to incremental forgetting. MSL+MOV~\cite{simon2022generalizing} uses Mahalanobis-style class similarity, stores historical exemplars, and applies exponential-moving-average distillation. TRIPS~\cite{peng2024multivariate} avoids storing raw images by modeling each old class with a multivariate Gaussian parameterized by its mean and covariance, and samples pseudo-features for distillation. CORF~\cite{xie2026cross} uses source-domain class and domain labels to construct cross-sample relations, together with confidence weighting and cascaded relational distillation.

These approaches establish the importance of preserving domain-robust representations during CIL, but rely on exemplar replay, pseudo-feature replay, or explicit domain supervision. Their evaluations are also generally organized around a small set of predefined domains, leaving the evolution of pretrained VLM generalization under broader intra-class shifts insufficiently characterized. We instead study an exemplar-free, source-domain-label-free setting and evaluate both class-knowledge retention and broad-coverage domain generalization throughout the incremental stream.

\section{The ImageNet-R-BC Dataset}
\label{sec:imagenet-r-bc}

ImageNet-R~\cite{imagenetr} contains artistic renditions of 200 ImageNet classes but was not designed to densely sample each class across broad rendering and contextual variations. We therefore construct \emph{ImageNet-R-BC}, retaining the same label space while expanding the intra-class domain coverage of each class.

\subsection{Domain Coverage}
\label{sec:imr-bc-template}

We organize intra-class variation along seven axes: artistic style, scene, illumination, weather, viewpoint, imaging technology, and texture or material. These axes cover both rendering changes, such as sketches and thermal images, and contextual changes, such as unusual scenes, lighting conditions, and viewpoints. The full domain template and query vocabulary are provided in the supplementary material.

\subsection{Construction Pipeline}
\label{sec:imr-bc-pipeline}

We construct ImageNet-R-BC through a four-stage pipeline. Candidate images are first retrieved with class-domain queries and filtered by GPT-4o~\cite{achiam2023gpt} to remove class or domain mismatches. DINOv3~\cite{simeoni2025dinov3} features then identify candidates that extend the visual coverage of the existing collection. Finally, three annotators remove incorrect samples, near-duplicates, severe textual artifacts, and images that violate object-level plausibility. The query construction, automatic filtering, and manual screening procedures are detailed in the supplementary material.

\subsection{Statistics}
\label{sec:imr-bc-stats}

ImageNet-R-BC is a dedicated evaluation set designed to measure intra-class domain generalization ability for each of the 200 ImageNet-R classes. It contains 31{,}616 images, with each class densely sampled across the seven domain axes listed above. The average per-class count is approximately 158 images, yielding a benchmark that covers a substantially wider range of intra-class visual styles. Additional representative samples and detailed per-class statistics are provided in the supplementary material. To support reproducible evaluation, we will publicly release all data in ImageNet-R-BC.

\section{Preliminaries}
\label{sec:preliminaries}

\subsection{Problem Formulation}
\label{sec:problem-formulation}

\noindent\textbf{Stage stream with broad intra-class domains.}
The training data arrive as a sequence of stages
$\{S_1, S_2, \ldots, S_N\}$. At stage $t$, the learner receives
$S_t = \{\mathcal{D}_t^1, \ldots, \mathcal{D}_t^K\}$, where
$\mathcal{D}_t^k = \{(x_i^k, y_i^k)\}_{i=1}^{N_t^k}$ denotes the
subset of training samples associated with the $k$-th visual style.
These samples are drawn from distinct intra-class styles, such as
real photos, sketches, paintings, or cartoons, and their labels
satisfy $y_i^k \in \mathcal{Y}_t$. The label sets introduced at
different stages are disjoint, that is,
$\mathcal{Y}_i \cap \mathcal{Y}_j = \varnothing$ for $i \ne j$.
The cumulative label set available at stage $t$ is
$\mathcal{C}_t = \bigcup_{s=1}^{t} \mathcal{Y}_s$.

DGCIL-Broad evaluates each class over a broad and densely sampled
set of intra-class visual variations rather than a predefined set
of held-out domains. Let $\mathcal{K}^{\mathrm{broad}}$ index these
variations, which include both training-like styles and styles not
observed during incremental training. At stage $t$, the unified
model is evaluated on all classes in $\mathcal{C}_t$ using
$\mathcal{E}_t = \{\mathcal{E}_t^k\}_{k \in
\mathcal{K}^{\mathrm{broad}}}$. Here,
$\mathcal{E}_t^k = \{(\tilde{x}_i^k,
\tilde{y}_i^k)\}_{i=1}^{M_t^k}$ denotes the test subset associated
with variation $k$, where $M_t^k$ is the number of samples in this
subset and $\tilde{y}_i^k \in \mathcal{C}_t$.
This protocol measures performance across the full mixture of
covered intra-class domains without requiring an explicit
seen--unseen domain partition.


\noindent\textbf{Training constraints.}
To evaluate the model's intrinsic domain generalization capability, we adopt a replay-free setting with no source-domain identifiers.
At stage $t$, the learner has access only to $S_t$, which precludes storing or regenerating samples from previous stages ($S_{<t} = \bigcup_{s=1}^{t-1} S_s$) for replay. In addition, no
source-domain identifier is provided during training.
Although $(x_i^k, y_i^k)$ belongs to $\mathcal{D}_t^k$,
the learner receives only the image--label pair, without its style index $k$.

\subsection{VLM for DGCIL-Broad}
\label{sec:clip-cil}

In this work, we consider DGCIL-Broad built on a pre-trained CLIP
model~\cite{clip} that maps images and texts
into a shared $d$-dimensional embedding space via a
visual encoder
$f^I : \mathcal{X} \to \mathbb{R}^d$
and a textual encoder
$f^T : \mathcal{W} \to \mathbb{R}^d$,
where $\mathcal{W}$ denotes the space of textual
prompts.
For each class $c \in \mathcal{C}_t$, we form the
textual prompt $w_c$ as
``a photo of a $[CLASS]_c$''.

Classification over the cumulative label set
$\mathcal{C}_t$ follows the standard VLM
recipe with a
learnable temperature $\tau > 0$:
\begin{equation}
  p(c \mid x) \;=\;
  \frac{\exp(\langle f^I(x),
  f^T(w_c)\rangle / \tau)}
       {\sum_{c' \in \mathcal{C}_t}
        \exp(\langle f^I(x),
        f^T(w_{c'})\rangle / \tau)} ,
  \label{eq:clip_zero_shot}
\end{equation}
where $\langle\cdot,\cdot\rangle$ denotes the inner product.

Let $\mathcal{H}$ denote the hypothesis space induced by
the VLM classifier above. At stage $t$, the goal of
DGCIL-Broad is to learn a predictor $h_t \in \mathcal{H}$
that minimizes the misclassification probability on
$\mathcal{E}_t$, which covers the full broad intra-class
domain axis $\mathcal{K}^{\mathrm{broad}}$:
\begin{equation}
  h_t^{\star} \;=\;
  \underset{h \in \mathcal{H}}{\arg\min}\;
  \mathbb{E}_{(x, y) \sim \mathcal{E}_t}\,
  \mathbb{I}[h(x) \ne y],
  \label{eq:dgcil_objective}
\end{equation}
where $\mathbb{I}[\cdot]$ is the indicator function.

\section{Method}
\label{sec:method}

\begin{figure*}[!t]
\centering
\includegraphics[width=\textwidth]{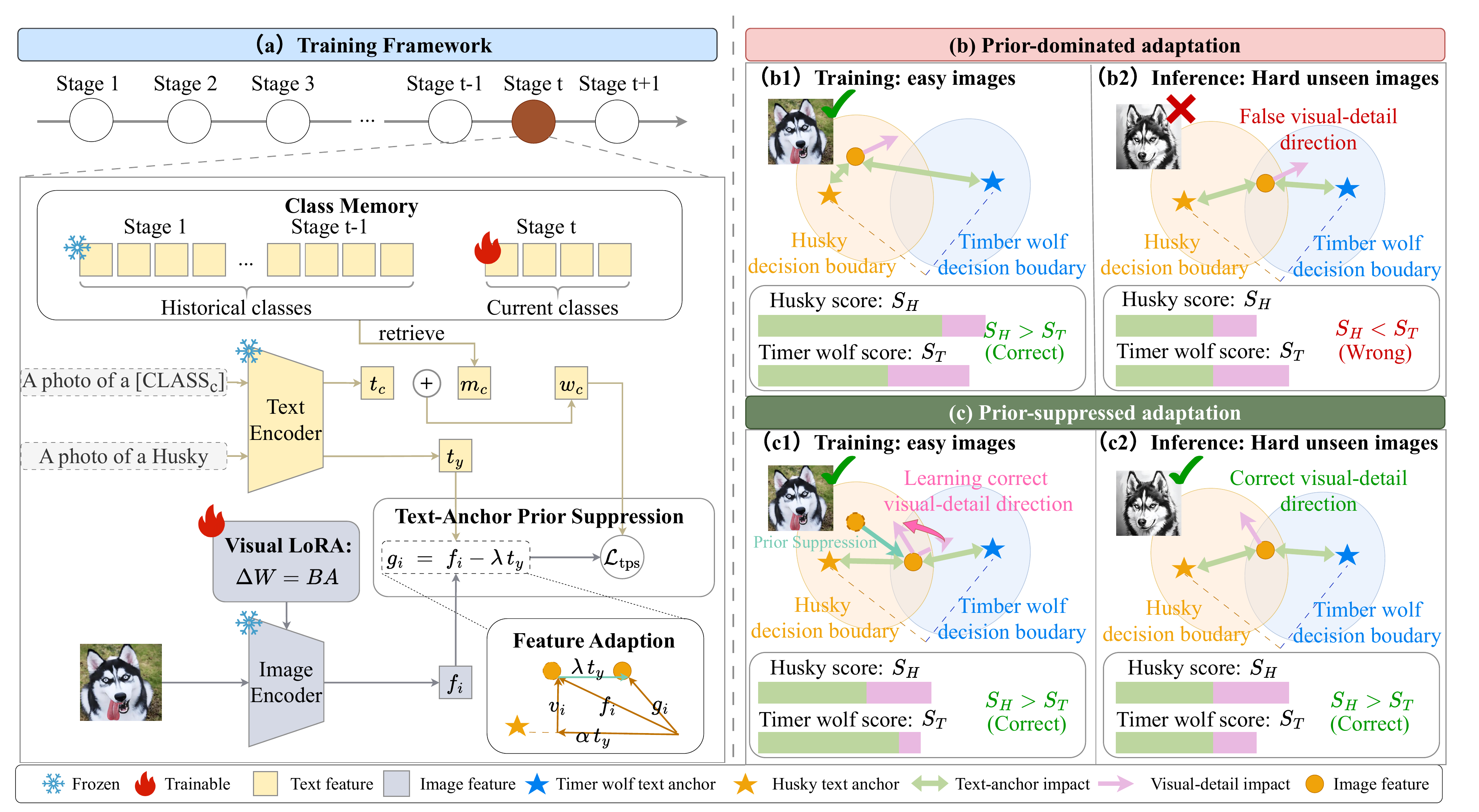}
\caption{Overview of TPSDA. (a) Visual LoRA adapts the frozen image encoder, while class memory retrieves the fixed offsets of historical classes and optimizes only the offsets of current classes. TPS subtracts a small component along the frozen ground-truth text anchor during training. (b) When the anchor prior dominates easy training samples, the adaptive modules learn an unreliable visual-detail direction that fails on hard unseen-domain images. (c) By suppressing this prior, TPS directs Visual LoRA and class memory toward visual evidence that remains discriminative under domain shifts. TPS is disabled at inference.}
\label{fig:method_overview}
\end{figure*}

In this section, we present Text-Anchor Prior-Suppressed Dual Adaptation (TPSDA), an exemplar-free method for mitigating catastrophic forgetting while preserving the cross-domain generalization of VLMs in DGCIL-Broad. As illustrated in Fig.~\ref{fig:method_overview}, TPSDA combines Visual LoRA, class memory, and Text-Anchor Prior Suppression (TPS). TPS suppresses the frozen ground-truth text anchor during training and is disabled at inference.

\subsection{Visual LoRA: Adapting Image Features to the Current Visual Distribution}

The VLM image encoder was pretrained mainly on natural web images, whereas incremental tasks may contain sketches, paintings, or cartoons. Full fine-tuning risks forgetting and overfitting, while freezing the encoder leaves a distribution gap.

We therefore attach a visual LoRA branch to the frozen image encoder. For a projection matrix $W$ in the visual Transformer, the adapted weight is
\begin{equation}
W' = W + \Delta W,
\qquad
\Delta W = BA,
\label{eq:lora_parameterization}
\end{equation}
where $A\in\mathbb{R}^{r\times d}$, $B\in\mathbb{R}^{d\times r}$, and $r\ll d$ enforce $\operatorname{rank}(\Delta W)\leq r$. The adapted feature $f_i=f^I_{\theta_0,\Delta\theta}(x)$ combines frozen parameters $\theta_0$ with low-rank updates $\Delta\theta$, limiting representation drift during exemplar-free CIL.

\subsection{Class Memory: Adapting Text Prototypes to the Current Image--Class Correspondence}

The frozen text prototype $t_c$ provides a stable semantic anchor but does not encode the image--class correspondence observed during incremental training. We therefore store a class-specific offset $m_c$ for each learned class and add it to the frozen prototype:
\begin{equation}
w_c = t_c + m_c,
\label{eq:memory_augmented_text}
\end{equation}
where $w_c$ is the text-side classifier used during training and inference. The TPS objective below optimizes these memory-augmented prototypes.

\paragraph{Stage-wise training and consolidation.}
At stage $t$, offsets for previously seen classes $c\in\mathcal{C}_{t-1}$ remain fixed, while only those for current classes $c\in\mathcal{Y}_t$ are optimized. The optimized offsets are then consolidated as fixed memory entries. Classes not yet introduced retain zero offsets, so $w_c=t_c$ until they are introduced.

\subsection{Text-Anchor Prior Suppression: Learning Discriminative Visual Details}
\label{sec:tps}

\paragraph{Text-Anchor Prior Dominance.}
VLM pretraining aligns an image with its class-specific text direction. For a sample of class $y$, we interpret the adapted image feature as
\begin{equation}
\begin{aligned}
f_i &= v_i + \alpha\, t_y,
\qquad \langle v_i, t_y\rangle = 0.
\end{aligned}
\label{eq:visual_anchor_decomposition}
\end{equation}
where $\alpha t_y$ is the orthogonal projection of $f_i$ onto the pretrained text anchor, and $v_i$ is the residual image-dependent evidence orthogonal to $t_y$. This geometric decomposition imposes no additional training constraint. The score for candidate class $c$ contains the anchor-derived term $\alpha\langle t_y,t_c\rangle$. When $t_c$ is close to $t_y$, this term increases both class scores but provides little evidence for distinguishing them. Easy source-domain samples may therefore be classified correctly without requiring Visual LoRA or class memory to learn the visual details needed on harder unseen-domain images. We refer to this effect as \textbf{text-anchor prior dominance}.

\begin{figure}[!t]
\centering
\includegraphics[width=\columnwidth]{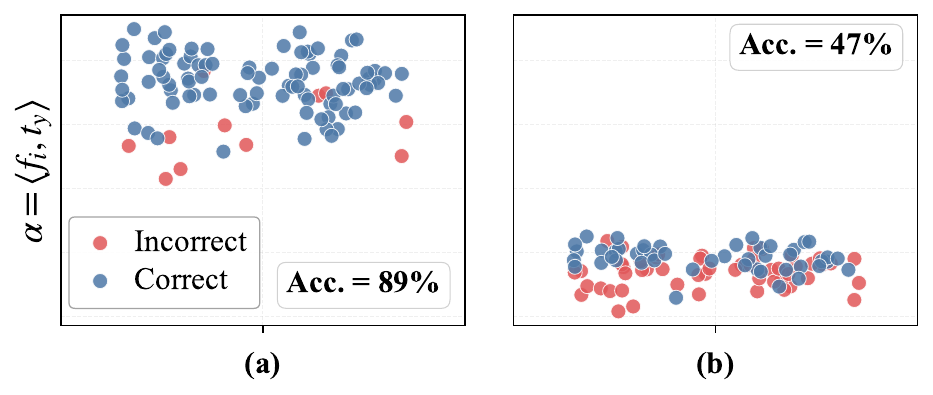}
\caption{Text-anchor diagnostic on 100 ImageNet-R images of the lion class. (a) Original Features shows the anchor coefficients of the image features. (b) Text Anchor Suppressed Features show the coefficients after removing half of the projected component. Horizontal jitter separates overlapping samples, and colors denote correct and incorrect predictions.}
\label{fig:anchor-dominance}
\end{figure}

Figure~\ref{fig:anchor-dominance} examines text-anchor dependence using 100 ImageNet-R images of the lion class and zero-shot CLIP ViT-B/16. For each normalized image feature $f_i$, we compute $\alpha=\langle f_i,t_y\rangle$ and compare the original prediction with a diagnostic intervention that removes half of the projected component, $g_i=f_i-0.5\alpha t_y$. This intervention reduces accuracy from 89\% to 47\%, indicating that the predictions depend strongly on the text-anchor direction.

\paragraph{Text-Anchor Prior Suppression.}
TPS reduces the contribution of this prior during training. For a training sample with label $y$, we construct the prior-suppressed image feature
\begin{equation}
g_i\;=\;f_i - \lambda\, t_y,
\label{eq:prior_removed_image_feature}
\end{equation}
where $t_y$ is the frozen text anchor of the ground-truth class and $\lambda=0.1$ controls the suppression strength. Removing a small component along $t_y$ weakens the anchor shortcut, so the training objective depends more on image-dependent evidence. The corrected feature $g_i$ is scored against the memory-augmented prototypes $w_c=t_c+m_c$; consequently, both Visual LoRA and the current class-memory offsets are optimized under the prior-suppressed score.

The prior-suppressed score for candidate class $c$ can be expanded as:
\begin{equation}
\begin{aligned}
\hat{s}_c(x)
&=\langle g_i, w_c\rangle\\
&=\langle f_i, t_c\rangle+\langle f_i, m_c\rangle
-\lambda\langle t_y, t_c\rangle-\lambda\langle t_y, m_c\rangle.
\end{aligned}
\label{eq:prior_suppressed_score_expansion}
\end{equation}
The first term is the VLM score, while the second captures the correction learned by class memory. The third term discounts the score induced by the proximity between the ground-truth and candidate frozen text anchors. TPS is applied to every candidate class, but this correction is particularly relevant when $t_c$ is close to $t_y$. In that case, the shared anchor component is strong but does not provide reliable evidence for separating the true class from its confusable competitor. The fourth term prevents the current class-memory offset from exploiting this shared anchor direction. Because $f_i$ is produced by Visual LoRA and $m_c$ is learned by class memory, the same prior-suppressed score directs both modules toward visual evidence that separates nearby classes.

\paragraph{Training objective.}
At stage $t$, we first compute the prior-suppressed scores
$\{\hat{s}_c(x)\}_{c\in\mathcal{C}_t}$ over all known classes.
To avoid treating historical classes as negatives and directly disrupting
their established representation space, we compute the training loss using
only the scores associated with the current-class subset $\mathcal{Y}_t$:
\begin{equation}
\mathcal{L}_{\mathrm{tps}}
\;=\;
-\log
\frac{
\exp( \langle g_i, w_y\rangle / \tau )
}{
\sum_{c \in \mathcal{Y}_t}
\exp( \langle g_i, w_c\rangle / \tau )
}.
\label{eq:tps_loss}
\end{equation}
The scores of historical classes are retained in the forward computation but
do not contribute to the training loss. Only the offsets of the current
classes and the Visual LoRA parameters receive gradients, while the
consolidated offsets of historical classes remain fixed.
\paragraph{Inference.}
At inference time the true label $y$ is unavailable, so text-Anchor prior suppression is disabled and the prediction is computed as a standard VLM-style softmax over inner products between the LoRA-adapted image feature $f_i$ and the memory-augmented text prototype $w_c$:
\begin{equation}
p(c \mid x)
\;=\;
\frac{
\exp( \langle f_i, w_c\rangle / \tau )
}{
\sum_{c' \in \mathcal{C}_t}
\exp( \langle f_i, w_{c'}\rangle / \tau )
}.
\label{eq:inference_logit}
\end{equation}

\begin{table*}[!t]
\centering
\resizebox{\textwidth}{!}{%
\begin{tabular}{llc*{12}{c}}
\toprule
\textbf{Method} & \textbf{Category} & \textbf{Replay}
& \multicolumn{4}{c}{\textbf{5 Stages}}
& \multicolumn{4}{c}{\textbf{10 Stages}}
& \multicolumn{4}{c}{\textbf{20 Stages}} \\
\cmidrule(lr){4-7}\cmidrule(lr){8-11}\cmidrule(lr){12-15}
& & & Historical & Known & Current & Unseen
& Historical & Known & Current & Unseen
& Historical & Known & Current & Unseen \\
\midrule
ZS-CLIP & ZS & $\times$
& 83.63 & 85.03 & 85.26 & \textbf{82.28}
& 85.12 & 85.87 & 86.00 & \textbf{82.17}
& 85.84 & 86.26 & 86.30 & \textbf{82.23} \\
\midrule
CoOp & DG & $\times$
& 8.98 & 44.87 & 86.89 & 63.05
& 26.72 & 45.33 & 89.99 & 45.77
& 42.09 & 51.40 & 91.31 & 47.82 \\
CoCoOp & DG & $\times$
& 48.59 & 66.13 & 87.34 & 62.26
& 47.53 & 59.53 & 90.32 & 55.49
& 54.99 & 61.23 & 92.03 & 54.02 \\
SeeCLIP & DG & $\times$
& 40.14 & 52.49 & 57.71 & 55.88
& 22.82 & 42.42 & 88.49 & 43.18
& 14.02 & 28.02 & \textbf{94.04} & 29.40 \\
CLIPood & DG & $\times$
& 68.18 & 77.92 & \textbf{89.35} & 71.36
& 70.02 & 75.90 & \textbf{91.78} & 68.75
& 67.53 & 71.66 & 93.57 & 63.73 \\
Osloprompt & DG & $\times$
& 75.49 & 80.76 & 86.50 & 77.00
& 75.62 & 79.03 & 87.24 & 73.30
& 76.57 & 78.40 & 87.26 & 72.10 \\
\midrule
ENGINE & CIL & $\times$
& 81.52 & 83.13 & 83.59 & --
& 81.12 & 82.56 & 84.56 & --
& 83.20 & 83.89 & 85.52 & -- \\
RAPF & CIL & $\times$
& 81.72 & 82.11 & 80.95 & --
& 83.03 & 83.17 & 82.46 & --
& 83.99 & 83.98 & 82.97 & -- \\
LADA & CIL & $\times$
& 80.30 & 80.01 & 75.65 & --
& 79.66 & 79.76 & 75.08 & --
& 78.39 & 78.52 & 73.77 & -- \\
ARIS & CIL & $\times$
& 79.23 & 80.73 & 80.25 & --
& 81.38 & 82.33 & 82.49 & --
& 82.16 & 82.75 & 83.21 & -- \\
\midrule
CLIPood-R & DGCIL & $\checkmark$
& 80.59 & 84.36 & 88.34 & 74.53
& 83.09 & 85.08 & 89.71 & 73.12
& 84.04 & 85.16 & 90.59 & 70.12 \\
Osloprompt-R & DGCIL & $\checkmark$
& 80.00 & 83.73 & 87.55 & 78.54
& 82.52 & 84.48 & 88.79 & 77.00
& 83.65 & 84.67 & 89.59 & 76.54 \\
\midrule
TPSDA (ours) & DGCIL & $\times$
& \textbf{84.26} & \textbf{85.40} & 85.20 & 82.22
& \textbf{85.89} & \textbf{86.51} & 86.49 & 82.01
& \textbf{86.41} & \textbf{86.77} & 86.49 & 81.46 \\
\bottomrule
\end{tabular}%
}
\caption{Average accuracy $\mathcal{A}_{t}$ (\%) on ImageNet-R-BC under 5-, 10-, and 20-stage class-incremental settings. Each result is averaged across all incremental stages. Higher is better. In the Category column, ZS, DG, CIL, and DGCIL denote zero-shot, domain generalization, class-incremental learning, and domain-generalized class-incremental learning methods, respectively. }
\label{tab:imagenet-r-bc-summary}
\end{table*}

\begin{figure*}[!t]
\centering
\includegraphics[width=\textwidth]{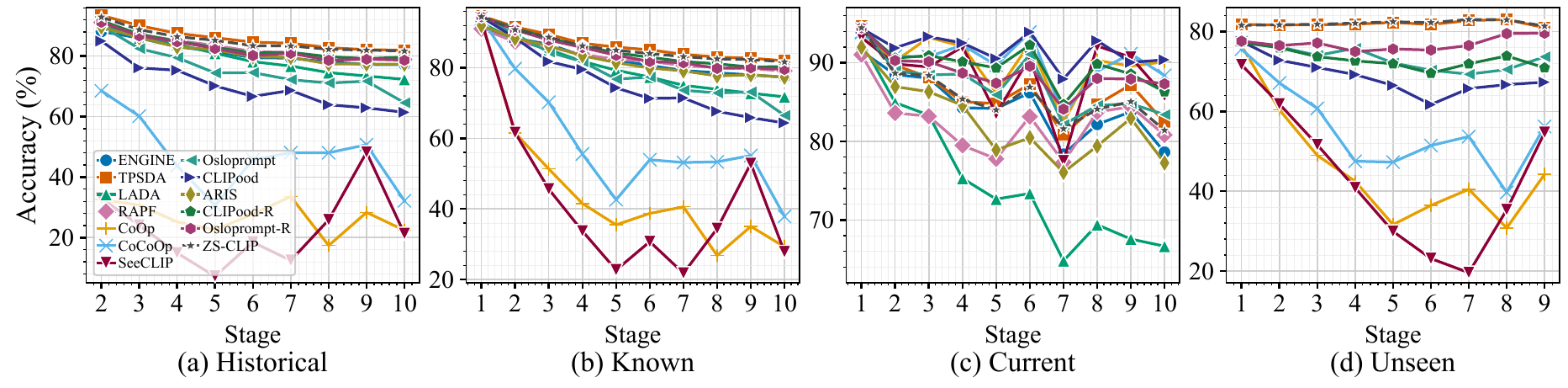}
\caption{Per-stage accuracy on the four ImageNet-R-BC evaluation subsets: (a) Historical, (b) Known, (c) Current, and (d) Unseen. Each curve corresponds to one compared method.}
\label{fig:per-stage-accuracy}
\end{figure*}

\section{Experiments}
\label{sec:experiments}

\subsection{Experimental Setup}

\noindent\textbf{Datasets}
Following the standard data split for ImageNet-R\cite{imagenetr}, we train incrementally on its training set and evaluate conventional CIL performance on its test set. We separately evaluate domain generalization on ImageNet-R-BC.

\noindent\textbf{Baselines}
We include ZS-CLIP as a zero-shot baseline. We compare against four VLM-based CIL methods: ENGINE~\cite{engine}, RAPF~\cite{RAPF}, LADA~\cite{luo2025lada}, and ARIS~\cite{xie2026area}. We also consider representative DG baselines: CoOp~\cite{CoOp}, CoCoOp~\cite{cocoop}, SeeCLIP~\cite{seeclip}, CLIPood~\cite{shu2023clipood}, and Osloprompt~\cite{gupta2025osloprompt}. TPSDA and the replay-free baselines share the same \textbf{exemplar-free, source-domain-label-free} training constraints.

Existing DGCIL methods were developed and evaluated with non-VLM backbones and require exemplar replay or explicit source-domain annotations. They are therefore not directly applicable to our experimental setting. To obtain DGCIL comparisons under a CLIP backbone, we equip CLIPood and Osloprompt with a 2000-image replay buffer, yielding CLIPood-R and Osloprompt-R.

\noindent\textbf{Implementation Details}
Experiments are implemented in PyTorch and run on an NVIDIA RTX 4090 GPU. All compared methods use a frozen CLIP ViT-B/16 backbone with CLIP weights pretrained on LAION-400M~\cite{openclip}. Visual LoRA is attached to the attention projection layers of the visual Transformer with rank $r=6$. We use the Adam optimizer with a learning rate of $1\times 10^{-3}$, a batch size of $64$, and $2$ epochs per stage. Following prior CIL work~\cite{engine}, we evaluate 5-, 10-, and 20-stage settings, corresponding to 40, 20, and 10 classes per stage, respectively. All other experimental settings are held fixed. The classes are shuffled once using random seed 1993, and the resulting order is shared by all methods and stage settings.

\noindent\textbf{Evaluation Protocol}
We report accuracy on four class subsets. \emph{Historical} contains classes from earlier stages, \emph{Known} contains all classes introduced through the current stage, and \emph{Current} contains only current-stage classes. These subsets use \emph{Known} as the candidate label set. \emph{Unseen} contains classes not yet introduced and is evaluated in an open-vocabulary setting with all classes as candidates. Following~\cite{L2P}, we report per-stage accuracy $\mathcal{A}_{t}$, average accuracy $\bar{\mathcal{A}} \;=\; \frac{1}{T} \sum_{t=1}^{T} \mathcal{A}_{t}$, and last-stage accuracy $\mathcal{A}_{T}$.

\subsection{Performance Comparison}

\paragraph{Results on ImageNet-R-BC.}

We compare TPSDA with replay-free CIL and DG methods on ImageNet-R-BC. The CIL baselines cannot be evaluated on Unseen classes under the open-vocabulary protocol because their incremental modules impose a fixed output dimensionality. As shown in Table~\ref{tab:imagenet-r-bc-summary}, TPSDA achieves the best Historical and Known accuracy under all three stage settings. Relative to the strongest trained replay-free baseline in each setting, 
TPSDA improves Historical accuracy by +2.54\%, +2.86\%, and +2.42\% and Known accuracy by +2.27\%, +3.34\%, and +2.79\% under the 5-, 10-, and 20-stage settings, respectively. 
These gains show that TPSDA prioritizes the retention of previously learned classes and overall known-class performance rather than maximizing accuracy on the current classes alone. TPSDA also improves Unseen accuracy over the strongest replay-free method by up to +9.36\%.

Despite storing no historical images, TPSDA outperforms the strongest replay-based baseline on Historical, Known, and Unseen accuracy under all three stage settings, with gains of at least +1.04\%.

Compared with the ZS-CLIP reference, TPSDA improves Historical and Known accuracy while keeping Unseen accuracy close to the zero-shot level. Adaptation to the current task fits the observed distribution, and the absence of source-domain information during training leaves generalization beyond the pretrained VLM hard to strengthen. Under these constraints, TPSDA still slightly exceeds ZS-CLIP on Historical and Known classes while holding Unseen accuracy near the zero-shot level. This balance differs from that of the DG methods, which obtain higher Current accuracy but whose Historical accuracy declines as the stream progresses. As shown in Figure~\ref{fig:per-stage-accuracy}, TPSDA sustains this advantage throughout the 10-stage stream.
\begin{table}[!t]
\centering
\resizebox{\columnwidth}{!}{%
\begin{tabular}{lc*{6}{c}}
\toprule
\textbf{Method} & \textbf{Replay}
& \multicolumn{2}{c}{\textbf{5 Stages}}
& \multicolumn{2}{c}{\textbf{10 Stages}}
& \multicolumn{2}{c}{\textbf{20 Stages}} \\
\cmidrule(lr){3-4}\cmidrule(lr){5-6}\cmidrule(lr){7-8}
& & $\bar{\mathcal{A}}$ $\uparrow$ & $\mathcal{A}_{T}$ $\uparrow$
& $\bar{\mathcal{A}}$ $\uparrow$ & $\mathcal{A}_{T}$ $\uparrow$
& $\bar{\mathcal{A}}$ $\uparrow$ & $\mathcal{A}_{T}$ $\uparrow$ \\
\midrule
ZS-CLIP & $\times$ & 80.58 & 75.45 & 80.59 & 73.12 & 82.14 & 75.48 \\
\midrule
ENGINE & $\times$ & 85.10 & 80.47 & 85.81 & 79.93 & 85.81 & 79.82 \\
RAPF & $\times$ & 83.84 & 79.25 & 84.67 & 79.58 & 85.57 & 79.65 \\
LADA & $\times$ & 80.75 & 71.77 & 80.24 & 69.98 & 78.75 & 69.00 \\
ARIS & $\times$ & 81.95 & 74.68 & 84.41 & 78.58 & 85.15 & 78.73 \\
\midrule
CLIPood-R & $\checkmark$ & 86.47 & 80.10 & 87.36 & 81.32 & \textbf{87.43} & 80.25 \\
Osloprompt-R & $\checkmark$ & 82.76 & 76.62 & 83.52 & 76.10 & 84.17 & 77.43 \\
\midrule
TPSDA (ours) & $\times$
& \textbf{87.89} & \textbf{83.43}
& \textbf{88.03} & \textbf{83.05}
& 87.33 & \textbf{81.07} \\
\bottomrule
\end{tabular}%
}
\caption{Class-incremental learning results (\%) on ImageNet-R under the 5-, 10-, and 20-stage settings. We report average accuracy $\bar{\mathcal{A}}$ and last-stage accuracy $\mathcal{A}_{T}$. Higher is better.}
\label{tab:imagenet-r-cil}
\end{table}

\paragraph{Results on ImageNet-R.}

We also compare our method with the CIL baselines on ImageNet-R. DG methods are excluded from this comparison because their retention of historical classes is substantially weaker. As shown in Table~\ref{tab:imagenet-r-cil}, TPSDA achieves the best average and last-stage accuracy under the 5- and 10-stage settings. Under the 20-stage setting, it retains the best last-stage accuracy and trails replay-based CLIPood-R in average accuracy by -0.10\%. These results demonstrate the strong adaptation and retention capabilities of TPSDA across different task granularities.

\subsection{Ablation Study}

\begin{table}[!t]
\centering
\resizebox{\columnwidth}{!}{%
\begin{tabular}{ccc*{6}{c}}
\toprule
\multicolumn{3}{c}{\textbf{Components}} & \multicolumn{4}{c}{\textbf{ImageNet-R-BC}} & \multicolumn{2}{c}{\textbf{ImageNet-R}} \\
\cmidrule(lr){1-3}\cmidrule(lr){4-7}\cmidrule(lr){8-9}
\textbf{CM} & \textbf{VL} & \textbf{TPS} & Historical & Known & Current & Unseen & $\bar{\mathcal{A}}$ & $\mathcal{A}_{T}$ \\
\midrule
$\times$     & $\times$     & $\times$     & 85.12 & 85.87 & 86.00 & 82.17 & 80.59 & 73.12 \\
\midrule
$\checkmark$ & $\checkmark$ & $\checkmark$ & \textbf{85.89} & 86.51 & 86.49 & 82.01 & \textbf{88.03} & \textbf{83.05} \\
$\checkmark$ & $\times$     & $\checkmark$ & 84.70 & 85.47 & 85.77 & 81.52 & 84.97 & 79.37 \\
$\times$     & $\checkmark$ & $\checkmark$ & 85.77 & \textbf{86.56} & \textbf{86.99} & 82.19 & 87.14 & 81.62 \\
$\checkmark$ & $\checkmark$ & $\times$     & 85.64 & 86.30 & 86.22 & 82.88 & 86.72 & 81.67 \\
$\times$     & $\checkmark$ & $\times$     & 85.53 & 86.33 & 86.66 & 82.22 & 85.86 & 80.08 \\
$\checkmark$ & $\times$     & $\times$     & 84.71 & 85.44 & 85.60 & \textbf{82.90} & 84.46 & 78.68 \\
\bottomrule
\end{tabular}%
}
\caption{Ablation under the 10-stage setting on ImageNet-R-BC and ImageNet-R. CM and VL denote Class Memory and Visual LoRA; the all-disabled configuration is ZS-CLIP.}
\label{tab:ablation}
\end{table}

Table~\ref{tab:ablation} shows that the three components play complementary roles. Their combination achieves the best average and last-stage accuracy on ImageNet-R, reaching 88.03\% and 83.05\%, while preserving the broad-domain generalization of ZS-CLIP: Historical, Known, and Current accuracy all improve, and Unseen accuracy changes by only -0.16\%. Visual LoRA provides the main adaptation capacity, as adding it to CM+TPS improves every ImageNet-R-BC subset and substantially raises both ImageNet-R metrics. Class memory favors stability over current-task plasticity. When combined with VL, it improves ImageNet-R retention and shifts ImageNet-R-BC performance toward Historical and Unseen classes, showing a consistent stabilizing effect across the two benchmarks. TPS improves adaptation when VL is enabled. Without CM, adding TPS increases Historical, Known, and Current accuracy while leaving Unseen accuracy nearly unchanged, and also improves both ImageNet-R metrics. Similar gains on ImageNet-R and the known-class subsets of ImageNet-R-BC are observed when CM is enabled. This pattern supports the intended role of TPS: it guides visual adaptation toward discriminative image details while largely preserving broad-domain generalization.

\subsection{Further Analysis}

\begin{figure}[!t]
\centering
\includegraphics[width=\columnwidth]{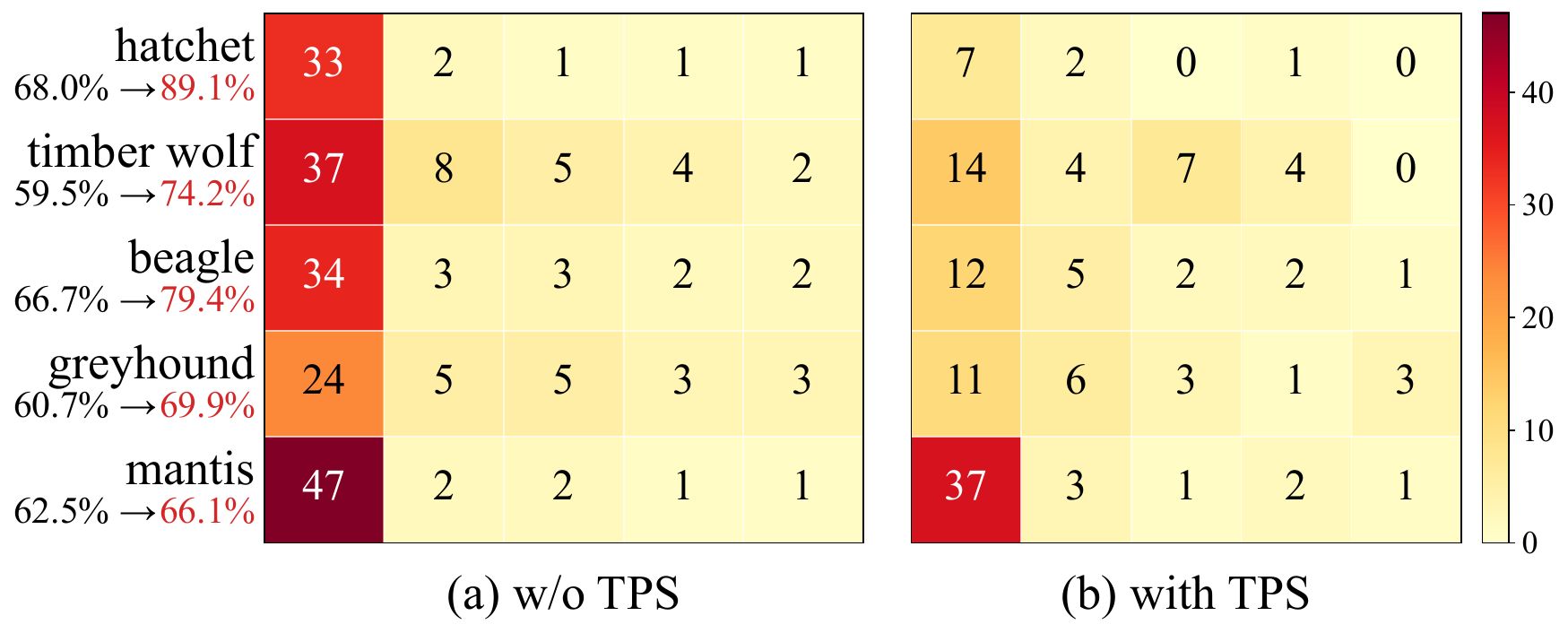}
\caption{Effect of TPS on the first five displayed classes from the extended 25-class analysis: (a) without TPS and (b) with TPS. The cells report confusion counts, and the left-side labels report the change in class-wise accuracy.}
\label{fig:tps-confusion}
\end{figure}

\paragraph{Class-level confusion analysis.}
To further analyze the effect of TPS, we investigate whether the text-anchor prior interferes with learning discriminative boundaries between easily confused classes and consequently weakens domain generalization. We compare the final-stage models trained with and without TPS on ImageNet-R-BC. We first construct an extended 25-class diagnostic set based on the improvement in class-wise accuracy after applying TPS, as detailed in the supplementary material. Figure~\ref{fig:tps-confusion} reports the first five displayed classes from this analysis: hatchet, timber wolf, beagle, polar bear, and greyhound. For each class, its five most frequent incorrect predictions without TPS are fixed as the columns of both confusion matrices. TPS reduces the dominant confusion count for each of the five classes. The confusion between timber wolf and husky drops from 37 to 14, while the confusion between hatchet and hammer drops from 33 to 7. Class-wise accuracy improves by 9.2 to 21.1 percentage points across these five classes. These results show that the text-anchor prior can hinder the learning of fine-grained distinctions between visually or semantically similar classes. Suppressing this prior directs the model toward discriminative visual details rather than the shared anchor proximity that ties confusable classes together, improving class separation under domain shifts.

\paragraph{Parameter sensitivity.}
We evaluate $r\in\{4,5,6,7,8\}$ and $\lambda\in\{0.01,0.05,0.1,0.15,0.2\}$, with complete results on ImageNet-R and ImageNet-R-BC provided in the supplementary material.
  ImageNet-R performs best under moderate suppression, while ImageNet-R-BC shows that Historical and Known accuracy peak around $\lambda\in\{0.05,0.1\}$ as Unseen
  accuracy decreases with larger $\lambda$. Performance varies little across ranks. We select $\lambda=0.1$ and rank $6$ to balance incremental adaptation and broad-
  domain generalization.

\section{Conclusion}

This work introduced DGCIL-Broad and ImageNet-R-BC to evaluate how VLM-based CIL methods preserve broad cross-domain generalization over the course of an incremental stream. TPSDA addresses this problem by combining Visual LoRA, class memory, and Text-Anchor Prior Suppression without storing historical images. Across the 5-, 10-, and 20-stage settings, TPSDA improves class-incremental accuracy while retaining the broad-domain performance inherited from the pretrained VLM. We hope this work will inspire further research on domain generalization in VLM-based incremental learning.

\bibliography{aaai2027}

\end{document}